\documentclass[sigconf,nonacm]{acmart}
\usepackage{tikz}
\usepackage{pgfplots}
\pgfplotsset{compat=1.18}
\usepackage{bigdelim}
\usepackage{fvextra}
\usetikzlibrary{arrows.meta,positioning}

\makeatletter
\ifdefined\acm@copyrightmode
  \setcopyright{none}
\fi
\ifdefined\lx@keywords@name
  \def\lx@keywords@name{Keywords}
\fi
\makeatother

\title[Selecting Conversational History under Tight Budgets with ROCC]{Selecting Conversational History for Retrieval under Tight Context Budgets with ROCC}
\author{Kai Schiffer}
\affiliation{%
  \institution{IU International University of Applied Sciences}
  \city{Erfurt}
  \country{Germany}}
\email{kai.schiffer@iu-study.org}

\author{Bertram Taetz}
\affiliation{%
  \institution{IU International University of Applied Sciences}
  \city{Erfurt}
  \country{Germany}}
\email{bertram.taetz@iu.org}

\begin{document}
\raggedbottom
\begin{abstract}
Conversational search must recover the context of follow-up questions
while keeping query processing efficient. We present Retrieval-Oriented
Context Compression (ROCC), a query-conditioned selector based on MiniLM,
trained on GPT-5.4 span annotations. Its compact, readable history
recovers retrieval quality under tight budgets and provides complementary
views through rewriting and direct retrieval. With frozen IterCQR and
fixed BM25 and ANCE backends, ROCC recovers over 70\% of the mean
reciprocal rank lost by recency truncation at 64 tokens on TopiOCQA.
In batches, selection and rewriting at 64 tokens reduce mean
model-processing time per query on TopiOCQA by 34.8\% compared
with 512-token IterCQR. On QReCC, direct retrieval gives the
stronger route. Optional fusion improves recall at all tested cutoffs
over 512-token IterCQR across both datasets and backends. These findings
motivate combining learned context selection, semantic reformulation,
and selected original wording.
\end{abstract}

\keywords{conversational search, query rewriting, history selection,
context compression, knowledge distillation}
\maketitle

\section{Introduction}
Conversational follow-ups often omit established information, requiring
context recovery across topic switches \cite{adlakha2022topiocqa}.
Query rewriting produces standalone search queries
\cite{anantha2021qrecc,jang2024itercqr}. Tight input budgets can truncate
older antecedents, while repeated history processing makes efficiency
important for responsive search dialogues.

QuReTeC selects history terms for query expansion conditioned on the
current query \cite{voskarides2020qretec}. Al-Thani et al. select content
from the latest answer before T5 rewriting \cite{althani2023selective}.
ROCC extends selection before rewriting to spans across earlier queries
and answers within its input window. Learning to Relate and HAConvDR
derive history relevance from retrieval effects
\cite{mo2023relate,mo2024haconvdr}. Our teacher labels context needed to
interpret the query, so we evaluate imitation and retrieval utility separately.

LLMLingua-2 supplies our distillation principle, transferring language-model
compression decisions to a task-agnostic token classifier
\cite{pan2024llmlingua2}. Extractive RECOMP selects query-relevant sentences
from retrieved documents for downstream generation \cite{xu2024recomp}.
ROCC distills query-conditioned history selection before rewriting and
retrieval, producing readable input without the teacher at inference.

With the trained IterCQR rewriter \cite{jang2024itercqr} and retriever fixed,
we test how much retrieval quality selection recovers under a 64-token
budget and whether rewriting savings exceed selection costs.
We provide the trained selector and code for our experiments at
\mbox{\url{https://github.com/lazur2006/ROCC}}.

\section{ROCC}
\begin{figure}[t]
\centering
\includegraphics{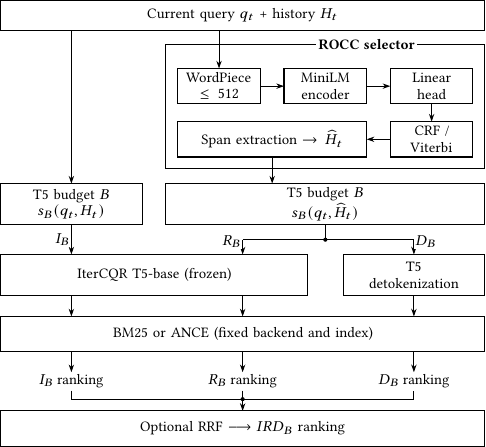}
\caption{ROCC inference for queries with history. $R$ and $D$
share the budgeted selected input. Rewriting and retrieval
remain frozen. RRF is optional.}
\Description{The current query and history enter WordPiece tokenization,
MiniLM, a linear label head, CRF with Viterbi decoding, and source-span
extraction. The current query and selected history share T5 serialization
and budgeting before branching into rewriting and detokenization.
The ordinary-history baseline uses the same budget and frozen rewriter.
The three search texts are retrieved separately using the same fixed
BM25 or ANCE backend. Their rankings can optionally be combined by RRF.}
\label{fig:routes}
\end{figure}

ROCC selects query-relevant spans from query--answer history $H_t$
for query $q_t$, yielding $\widehat H_t$ before input budget $B$
is applied. Figure~\ref{fig:routes} shows three routes.
$I_B$ rewrites ordinary history, $R_B$ rewrites selected history,
and $D_B$ retrieves directly from the budgeted selected input.
We compare these routes to separate selection from rewriting,
then optionally fuse their rankings ($IRD_B$) to test
complementary retrieval signals.

\subsection{Teacher and student}
We use GPT-5.4 through Azure OpenAI to annotate 38,432 TopiOCQA training
queries with at least two previous turns, using temperature zero.
Given only the current query and history, the teacher copies
spans identifying entities, concepts,
key terms, definitions, and relation cues. The prompt targets roughly
20--40 words, prioritizes the latest coherent topic, and permits earlier
turns. We align spans to their source fields, automatically repairing
unique matches and rejecting invalid spans (Appendix~\ref{app:repro}).

The 33.4-million-parameter student combines the 12-layer,
384-dimensional \texttt{all-MiniLM-L12-v2} encoder
\cite{wang2020minilm,minilmcheckpoint}, a linear head, and a linear-chain
conditional random field (CRF) \cite{lafferty2001crf}. Its input pairs
the current query with recent-first history. A 512-WordPiece window
preserves the query and removes the oldest excess history.

We collapse the semantic roles assigned by the teacher into O (discard), B-KEEP
(begin a retained span), and I-KEEP (continue that span).
For the $r$ visible history tokens, training combines inverse-frequency
weighted token cross-entropy with length-normalized CRF negative
log-likelihood, yielding
\begin{equation}
 \mathcal{L}=\mathcal{L}_{\mathrm{CE}}^{\mathrm{weighted}}
 -\frac{1}{r}\log p_{\mathrm{CRF}}(\mathbf y^*\mid q_t,H_t).
\end{equation}
Weighted cross-entropy strengthens rare KEEP emission signals, while
the CRF jointly learns emissions and transitions for coherent sequences.

Using this loss formulation, we fine-tune all parameters for three
epochs with AdamW, learning rate
$5\times10^{-5}$, batch size 8, weight decay 0.01, 6\% warm-up,
and linear decay. Viterbi decoding returns the highest-scoring sequence.
We copy retained spans into their original query or answer fields in
source order, then apply the rewriter budget. Inference is teacher-free.
On 2,104 held-out TopiOCQA development queries with at least two prior
turns, KEEP-token micro-F1 is 0.6209 and exact BIO-span micro-F1 is
0.3495 against teacher labels, evaluated on visible history WordPieces.

\subsection{Retrieval routes}
The shared IterCQR serializer $s_B(q_t,H)$ prioritizes the current query,
then adds recent-first history with each answer preceding its query.
Each field is capped at 32 T5 tokens before the total budget $B$,
including prefixes and special tokens. ROCC selects spans before
these field and total limits are applied.

Let $g$ be the frozen, TopiOCQA-trained IterCQR T5-base rewriter,
using greedy decoding with a maximum output length of 32 tokens.
For queries with history, we compare three search texts
\begin{align}
 I_B &= g\bigl(s_B(q_t,H_t)\bigr),\nonumber\\
 R_B &= g\bigl(s_B(q_t,\widehat H_t)\bigr),\nonumber\\
 D_B &= \operatorname{detokenize}\bigl(s_B(q_t,\widehat H_t)\bigr).
\end{align}
On the first turn, we skip selection. $R_B$ reuses $I_B$, and $D_B$
passes $q_t$ directly to the retriever without T5 serialization.

We also evaluate optional equal-weight reciprocal rank fusion (RRF)
\cite{cormack2009rrf}, scoring passage $d$ by
$\sum_L(10+\operatorname{rank}_L(d))^{-1}$ over rankings $L$ containing $d$.
We hypothesize that combining these contextual views improves
coverage of relevant passages. We denote three-route fusion
by $IRD_B$ and compare it with $I_B+R_B$, $I_B+D_B$, $R_B+D_B$, and
$I_{512}+D_{64}$. Each ranking contains 1,000 passages. Identical
search texts are merged before fusion.

\section{Experimental Setup}
\begin{table*}[t]
\caption{Retrieval and mean model-processing time.
Paired 95\% intervals versus $I_{512}$ use conversation bootstrap for retrieval
and five-run Student-$t$ estimates for time. $\blacktriangle$, $\blacktriangledown$
and $\circ$ indicate intervals above, below and including zero.
Time covers selection and rewriting. Bold marks retrieval maxima per dataset and column.}
\label{tab:main}
\centering
\begingroup
\setlength{\tabcolsep}{4pt}
\begin{tabular}{@{}ll*{8}{r}r@{}}
\toprule
\multicolumn{11}{@{}l}{\textbf{TopiOCQA Dev (2,514 queries, 205 conversations)}}\\
 & & \multicolumn{4}{c}{BM25} & \multicolumn{4}{c}{ANCE} & Time\\
\cmidrule(lr){3-6}\cmidrule(lr){7-10}
\multicolumn{2}{@{}l}{Route} & MRR & R@10 & R@100 & R@1000 & MRR & R@10 & R@100 & R@1000 & ms/query\\
\midrule
\multicolumn{2}{@{}l}{IterCQR default ($I_{512}$)} & $0.1656$ & $0.2932$ & $0.5310$ & $0.7534$
 & $\mathbf{0.2551}$ & $0.4181$ & $0.6146$ & $0.7387$ & $52.8$\\
\multicolumn{2}{@{}l}{IterCQR truncated ($I_{64}$)} & $0.1446^{\blacktriangledown}$ & $0.2458^{\blacktriangledown}$ & $0.4312^{\blacktriangledown}$ & $0.6130^{\blacktriangledown}$
 & $0.2116^{\blacktriangledown}$ & $0.3429^{\blacktriangledown}$ & $0.4924^{\blacktriangledown}$ & $0.6146^{\blacktriangledown}$ & $28.7^{\blacktriangledown}$\\
\ldelim\{{3}{*}[\shortstack{ROCC\\(our approach)}] & $R_{64}$ & $0.1598^{\circ}$ & $0.2860^{\circ}$ & $0.5219^{\circ}$ & $0.7418^{\circ}$
 & $0.2440^{\blacktriangledown}$ & $0.4105^{\circ}$ & $0.5915^{\blacktriangledown}$ & $0.7263^{\circ}$ & $34.4^{\blacktriangledown}$\\
 & $D_{64}$ & $0.1570^{\circ}$ & $0.2665^{\blacktriangledown}$ & $0.5215^{\circ}$ & $0.7434^{\circ}$
 & $0.1741^{\blacktriangledown}$ & $0.3007^{\blacktriangledown}$ & $0.4905^{\blacktriangledown}$ & $0.6508^{\blacktriangledown}$ & $7.9^{\blacktriangledown}$\\
 & $IRD_{64}$ & $\mathbf{0.1846}^{\blacktriangle}$ & $\mathbf{0.3198}^{\blacktriangle}$ & $\mathbf{0.5871}^{\blacktriangle}$ & $\mathbf{0.8027}^{\blacktriangle}$
 & $0.2463^{\circ}$ & $\mathbf{0.4368}^{\blacktriangle}$ & $\mathbf{0.6376}^{\blacktriangle}$ & $\mathbf{0.7733}^{\blacktriangle}$ & $57.0^{\circ}$\\
\bottomrule
\end{tabular}
\par\smallskip
\begin{tabular}{@{}ll*{8}{r}@{}}
\toprule
\multicolumn{10}{@{}l}{\textbf{QReCC Test (8,209 queries, 2,365 conversations)}}\\
 & & \multicolumn{4}{c}{BM25} & \multicolumn{4}{c}{ANCE}\\
\cmidrule(lr){3-6}\cmidrule(lr){7-10}
\multicolumn{2}{@{}l}{Route} & MRR & R@10 & R@100 & R@1000 & MRR & R@10 & R@100 & R@1000\\
\midrule
\multicolumn{2}{@{}l}{IterCQR default ($I_{512}$)} & $0.4494$ & $0.6227$ & $0.8351$ & $0.9299$
 & $0.3995$ & $0.6176$ & $0.7977$ & $0.8807$\\
\multicolumn{2}{@{}l}{IterCQR truncated ($I_{64}$)} & $0.4391^{\blacktriangledown}$ & $0.6079^{\blacktriangledown}$ & $0.8102^{\blacktriangledown}$ & $0.9088^{\blacktriangledown}$
 & $0.3775^{\blacktriangledown}$ & $0.5836^{\blacktriangledown}$ & $0.7629^{\blacktriangledown}$ & $0.8507^{\blacktriangledown}$\\
\ldelim\{{3}{*}[\shortstack{ROCC\\(our approach)}] & $R_{64}$ & $0.4144^{\blacktriangledown}$ & $0.5962^{\blacktriangledown}$ & $0.8175^{\blacktriangledown}$ & $0.9159^{\blacktriangledown}$
 & $0.3799^{\blacktriangledown}$ & $0.5946^{\blacktriangledown}$ & $0.7757^{\blacktriangledown}$ & $0.8647^{\blacktriangledown}$\\
 & $D_{64}$ & $0.4794^{\blacktriangle}$ & $0.6711^{\blacktriangle}$ & $0.9031^{\blacktriangle}$ & $0.9635^{\blacktriangle}$
 & $0.4100^{\blacktriangle}$ & $0.6173^{\circ}$ & $0.7888^{\circ}$ & $0.8740^{\circ}$\\
 & $IRD_{64}$ & $\mathbf{0.4915}^{\blacktriangle}$ & $\mathbf{0.7066}^{\blacktriangle}$ & $\mathbf{0.9185}^{\blacktriangle}$ & $\mathbf{0.9792}^{\blacktriangle}$
 & $\mathbf{0.4233}^{\blacktriangle}$ & $\mathbf{0.6604}^{\blacktriangle}$ & $\mathbf{0.8495}^{\blacktriangle}$ & $\mathbf{0.9183}^{\blacktriangle}$\\
\bottomrule
\end{tabular}
\endgroup
\end{table*}

\paragraph{Data and retrieval.}
We evaluate all 2,514 TopiOCQA development queries
\cite{adlakha2022topiocqa}, including those without history, and
8,209 QReCC test queries with at least one annotated relevant passage
mapped to the collection \cite{anantha2021qrecc}. Their histories retain
all earlier conversation turns, including turns without such annotations.
Applying the TopiOCQA-trained selector and rewriter to QReCC without
adaptation makes this an out-of-domain (OOD) transfer evaluation.
We built the BM25 and ANCE indexes from the released passage corpora,
excluding empty passages during QReCC indexing. We compare lexical
BM25 \cite{robertson2009bm25} with dense ANCE \cite{xiong2021ance}.
BM25 uses $(k_1,b)=(0.9,0.4)$ for TopiOCQA and
$(0.82,0.68)$ for QReCC. ANCE uses the
\texttt{ance-msmarco-passage} checkpoint, a 64-token query limit,
and inner-product retrieval. Each backend and index remain fixed
across routes within a dataset.

\paragraph{Selection controls.}
On TopiOCQA BM25, $C_{64}$ ranks complete prior query--answer turns by
decreasing cosine similarity to the current query. The original frozen
MiniLM encoder uses normalized mean-pooled embeddings with 256-WordPiece
limits. Queries and turns are embedded separately, and all remain below
this limit. We apply the $I_{64}$ serializer and budget.
$C_{\mathrm{match}}$ further truncates each input to its corresponding
$R_{64}$ length, matching all 2,514 queries individually.

\paragraph{Effectiveness and uncertainty.}
We report mean reciprocal rank (MRR) over the first 1,000 passages and
recall at 10, 100, and 1,000. Paired 95\% percentile intervals use
10,000 conversation-bootstrap resamples, carrying all eligible queries
from each sampled conversation together and retaining query-weighted
means. All routes share the same resamples. We stratify queries with
history by depth and, for TopiOCQA, by topic switches
between consecutive turns.

We also fuse one greedy and two sampled rewrites of the same ordinary
input ($G+2S$), at budgets 64 and 512. Sampling uses temperature 1,
top-$k$ 50, top-$p$ 1, and a maximum output length of 32.
The $G+2S$ comparison at budget 64 uses the same per-input token limit
as the routes in $IRD_{64}$.

\paragraph{Model-processing cost.}
We measure synchronized selection and rewriting time on all TopiOCQA
queries, with batches of up to 16 on one RTX 4070 Laptop GPU.
Each of five process runs starts with five warm-up batches per component.
Dividing total route time by 2,514 gives the batched average per query.
Shared $I_{64}$/$R_{64}$ rewrite inputs are processed once.
Time intervals use two-sided 95\% Student-$t$ estimates over the five
matched run differences. We exclude retrieval and fusion because
the measurement isolates rewriting efficiency including selector overhead.

\paragraph{AI-assisted implementation.}
We specified the architecture and methods. OpenAI Codex generated
selection, fusion, and statistical code under iterative functional review,
including component interactions. We controlled integration, revisions,
design decisions, and final approval.

\section{Results}

\subsection{Quality Recovery}
On TopiOCQA, reducing the ordinary rewriter budget from 512 to 64
tokens lowers MRR by 12.7\% with BM25 and 17.0\% with ANCE
(Table~\ref{tab:main}). Selected-history rewriting recovers
0.0152 MRR $[0.0048,0.0259]$ with BM25 and
0.0323 $[0.0209,0.0440]$ with ANCE relative to $I_{64}$.
Measured as
$(\mathrm{MRR}(R_{64})-\mathrm{MRR}(I_{64}))/
(\mathrm{MRR}(I_{512})-\mathrm{MRR}(I_{64}))$,
this recovers 72.3\% $[28.7,120.3]$ and 74.4\% $[52.8,98.1]$
of the truncation loss, respectively.
The remaining relative losses against $I_{512}$ are 3.5\% and 4.4\%.

Cosine-ranked turns yield BM25 MRR 0.1319 and R@1000 0.6106
at 56.66 mean input tokens ($C_{64}$). Matching each $R_{64}$ length
gives 40.89 mean tokens, MRR 0.1094, and R@1000 0.5163
($C_{\mathrm{match}}$). Relative to $C_{64}$, $R_{64}$ gains
0.0279 $[0.0179,0.0381]$ MRR. Its gain over $C_{\mathrm{match}}$
is 0.0504 $[0.0383,0.0631]$.

\begin{table}[t]
\caption{MRR differences $R_{64}-I_{64}$ by history depth and
topic-switch status. Interval markers follow Table~\ref{tab:main}.}
\label{tab:strata}
\centering
\begin{tabular}{@{}lrrr@{}}
\toprule
Subset & Queries & $\Delta$ BM25 & $\Delta$ ANCE\\
\midrule
\multicolumn{4}{@{}l}{\textbf{TopiOCQA}}\\
All with history & 2,309 & $+0.0166^{\blacktriangle}$ & $+0.0352^{\blacktriangle}$\\
1 prior turn & 205 & $-0.0244^{\circ}$ & $-0.0346^{\circ}$\\
2--4 prior turns & 615 & $+0.0092^{\circ}$ & $+0.0297^{\blacktriangle}$\\
$\geq 5$ prior turns & 1,489 & $+0.0253^{\blacktriangle}$ & $+0.0471^{\blacktriangle}$\\
No topic switch & 1,637 & $+0.0166^{\blacktriangle}$ & $+0.0342^{\blacktriangle}$\\
Topic switch & 672 & $+0.0165^{\circ}$ & $+0.0377^{\blacktriangle}$\\
\midrule
\multicolumn{4}{@{}l}{\textbf{QReCC}}\\
All with history & 6,852 & $-0.0296^{\blacktriangledown}$ & $+0.0028^{\circ}$\\
1 prior turn & 1,343 & $-0.0423^{\blacktriangledown}$ & $-0.0066^{\circ}$\\
2--4 prior turns & 3,625 & $-0.0346^{\blacktriangledown}$ & $+0.0093^{\circ}$\\
$\geq 5$ prior turns & 1,884 & $-0.0109^{\circ}$ & $-0.0029^{\circ}$\\
\bottomrule
\end{tabular}
\end{table}

On TopiOCQA, the estimated MRR difference $R_{64}-I_{64}$ rises
across the three depth groups and is positive after topic switches
(Table~\ref{tab:strata}).

\subsection{Input Compression and Cost}
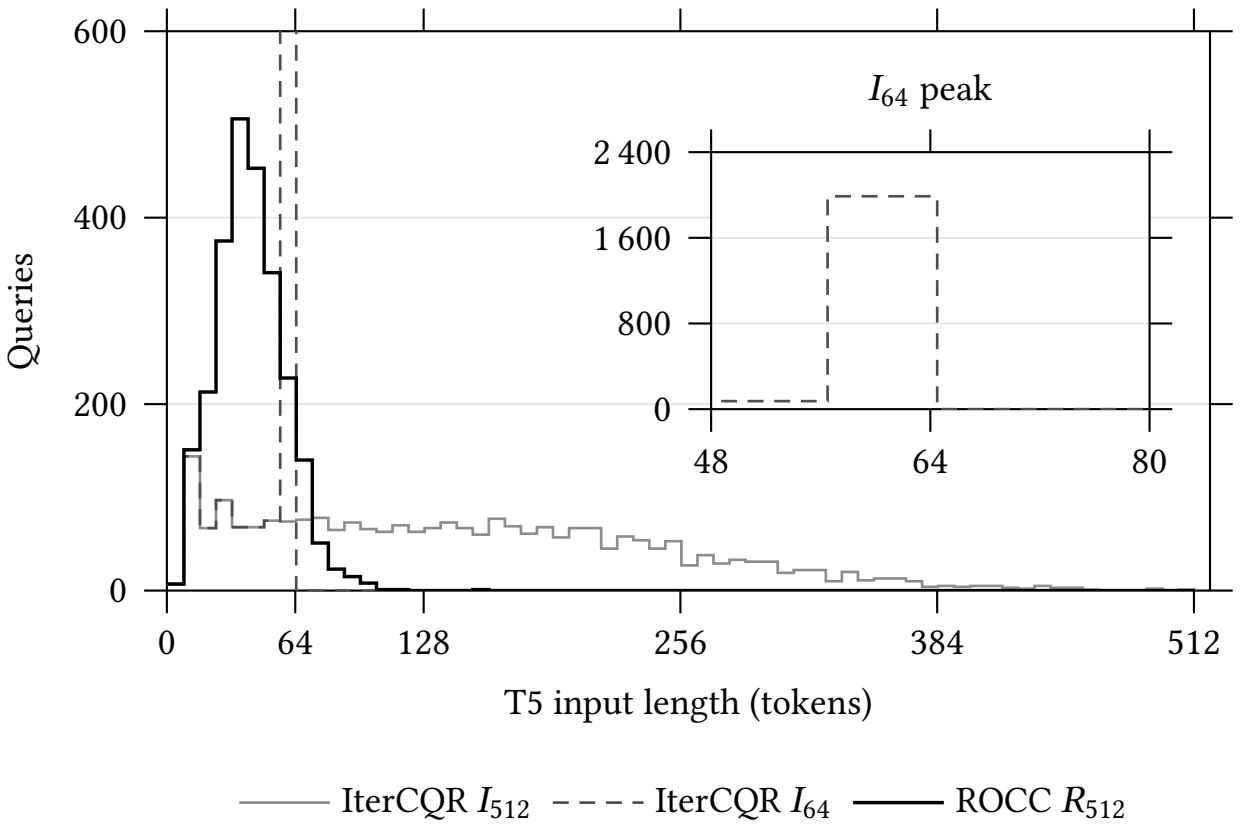
\begin{figure}[t]
\centering
\begingroup
\pgfplotsset{
  compression axis/.style={
    scale only axis,width=69mm,height=37mm,
    axis lines=box,axis line style={black,line width=.4pt},
    tick align=outside,tick style={black,line width=.4pt},
    tick label style={font=\footnotesize},label style={font=\footnotesize},
    xmin=0,xmax=520,ymin=0,enlargelimits=false,
    xtick={0,64,128,256,384,512},
    ymajorgrids,grid style={black!12,line width=.3pt},
    scaled ticks=false,/pgf/number format/.cd,fixed,1000 sep={\,},
    /pgfplots/.cd},
  compression I512/.style={black!45,solid,line width=.5pt,const plot,no marks},
  compression I64/.style={black!70,densely dashed,line width=.5pt,const plot,no marks},
  compression R/.style={black,solid,line width=.65pt,const plot,no marks}}
\begin{tikzpicture}
\begin{axis}[compression axis,name=length-topiocqa,
  at={(0,0)},anchor=south west,
  ymax=600,ytick={0,200,400,600},
  xlabel={T5 input length (tokens)},ylabel={Queries},
  legend style={at={(.5,-.31)},anchor=north,draw=none,
    font=\footnotesize,legend columns=3,
    /tikz/every even column/.append style={column sep=1.5pt}},
  legend cell align=left]
\addplot[compression I512] table[col sep=comma,x=edge,y=I512]
  {figures/data/compression_topiocqa.csv};
\addlegendentry{IterCQR $I_{512}$}
\addplot[compression I64] table[col sep=comma,x=edge,y=I64]
  {figures/data/compression_topiocqa.csv};
\addlegendentry{IterCQR $I_{64}$}
\addplot[compression R] table[col sep=comma,x=edge,y=R512]
  {figures/data/compression_topiocqa.csv};
\addlegendentry{ROCC $R_{512}$}
\end{axis}
\begin{axis}[compression axis,
  at={(length-topiocqa.south west)},anchor=south west,
  /tikz/xshift=36mm,/tikz/yshift=12mm,
  width=29mm,height=17mm,
  xmin=48,xmax=80,xtick={48,64,80},
  ymax=2400,ytick={0,800,1600,2400},
  axis background/.style={fill=white},
  title={$I_{64}$ peak},title style={font=\footnotesize,yshift=-1pt}]
\addplot[compression I64] table[col sep=comma,x=edge,y=I64]
  {figures/data/compression_topiocqa.csv};
\end{axis}
\end{tikzpicture}
\endgroup
\caption{T5 input lengths on all 2,514 TopiOCQA development queries
(8-token bins). ROCC $R_{512}$ is compact before the 64-token total
cap. The inset shows the $I_{64}$ truncation peak on its full scale.}
\Description{Histogram of serialized rewriter input lengths. Ordinary
history at budget 512 has a broad distribution. Recency truncation
concentrates inputs near 64 tokens. Selected history at budget 512
is concentrated below 64 tokens. All three series include all 2,514
queries. The inset uses a separate count scale to show the full
I64 peak, which exceeds the main-panel range.}
\label{fig:compression}
\end{figure}
ROCC makes most inputs compact before the 64-token total cap
(Figure~\ref{fig:compression}).
Mean serialized T5 input lengths are
150.1 tokens for $I_{512}$, 56.7 for $I_{64}$, 41.9 for $R_{512}$, and
40.9 for $R_{64}$. The 72.1\% reduction from $I_{512}$ to $R_{512}$
measures compression of the rewriter input. The final 64-token cap
binds for only 9.5\% of selected inputs, compared with 76.1\% of
ordinary inputs. $D_{64}$ shares the selected input with $R_{64}$.

Selection plus rewriting takes 34.4 ms/query versus 52.8 ms for
$I_{512}$, a 34.8\% reduction with paired difference $-18.4$
$[-27.8,-9.0]$ ms. Relative to $I_{64}$, $R_{64}$ adds 5.7
$[2.1,9.2]$ ms. $IRD_{64}$ takes 57.0 ms/query, an 8.0\% increase
over $I_{512}$ with difference 4.2 $[-6.8,15.2]$ ms.
The fusion route processes two rewrite views.

\subsection{Cross-Dataset Transfer}
On QReCC, $R_{64}$ lowers BM25 MRR by 0.0247 relative to $I_{64}$.
The small ANCE gain of 0.0024 is not statistically significant.
Direct retrieval ($D_{64}$) exceeds $I_{512}$ by 0.0301 MRR with BM25
and 0.0105 with ANCE.

With the same selected context, $D_{64}$ scores 0.1741 versus
0.2440 for $R_{64}$ on TopiOCQA ANCE. Mo et al. report a similar
contrast with ANCE, where expansion with all historical queries
outperforms their rewrite baseline on QReCC but not TopiOCQA
\cite{mo2023relate}. Our results are consistent with this pattern.
We hypothesize that the value of reformulation depends on both the
contextual dependencies in a dataset and the training domain of the rewriter.

\subsection{Complementary Retrieval Views}
\begin{table}[t]
\caption{Fusion MRR. Subscripts denote input budgets.
Route markers follow Table~\ref{tab:main}, relative to $IRD_{64}$;
bold marks column maxima. Bottom: $IRD_{64}-(I_{64}+R_{64})$ on
TopiOCQA with history, without/with topic switches; markers vs.\ zero.}
\label{tab:fusion}
\centering
\begingroup
\setlength{\tabcolsep}{3pt}
\begin{tabular}{@{}lrrrr@{}}
\toprule
 & \multicolumn{2}{c}{TopiOCQA} & \multicolumn{2}{c}{QReCC}\\
\cmidrule(lr){2-3}\cmidrule(lr){4-5}
Route & BM25 & ANCE & BM25 & ANCE\\
\midrule
$I_{64}+R_{64}$ & $0.1738^{\blacktriangledown}$ & $0.2481^{\circ}$ & $0.4537^{\blacktriangledown}$ & $0.3935^{\blacktriangledown}$\\
$I_{64}+D_{64}$ & $0.1717^{\blacktriangledown}$ & $0.2209^{\blacktriangledown}$ & $0.4909^{\circ}$ & $0.4180^{\blacktriangledown}$\\
$R_{64}+D_{64}$ & $0.1699^{\blacktriangledown}$ & $0.2284^{\blacktriangledown}$ & $0.4676^{\blacktriangledown}$ & $0.4107^{\blacktriangledown}$\\
$I_{512}+D_{64}$ & $0.1821^{\circ}$ & $0.2479^{\circ}$ & $\mathbf{0.4930}^{\circ}$ & $\mathbf{0.4265}^{\circ}$\\
$IRD_{64}$ & $\mathbf{0.1846}$ & $0.2463$ & $0.4915$ & $0.4233$\\
$(G+2S)_{64}$ & $0.1532^{\blacktriangledown}$ & $0.2154^{\blacktriangledown}$ & $0.4523^{\blacktriangledown}$ & $0.3842^{\blacktriangledown}$\\
$(G+2S)_{512}$ & $0.1809^{\circ}$ & $\mathbf{0.2624}^{\blacktriangle}$ & $0.4639^{\blacktriangledown}$ & $0.4056^{\blacktriangledown}$\\
\midrule
\multicolumn{5}{@{}l@{}}{$\Delta D_{64}$: BM25 $+0.0168^{\blacktriangle}/-0.0046^{\circ}$; ANCE $+0.0090^{\blacktriangle}/-0.0283^{\blacktriangledown}$}\\
\bottomrule
\end{tabular}
\endgroup
\end{table}

$IRD_{64}$ exceeds $I_{512}$ in three of four MRR settings and
improves recall at 10, 100, and 1,000 in all four, with all twelve
recall-difference intervals above zero (Table~\ref{tab:main}).
Among 64-token pairs, $I_{64}+R_{64}$ is strongest on TopiOCQA
ANCE and $I_{64}+D_{64}$ on QReCC. Combining $I_{512}$ with
$D_{64}$ yields the highest QReCC MRR (Table~\ref{tab:fusion}).

At the matched 64-token budget, $IRD_{64}$ exceeds $G+2S$ by
0.0314 and 0.0309 MRR on TopiOCQA and by 0.0391 with each QReCC
backend. All four difference intervals lie above zero. With a
512-token input, $G+2S$ reaches the highest TopiOCQA ANCE MRR in
Table~\ref{tab:fusion}. On TopiOCQA, $D_{64}$ contributes complementary
signals without topic switches. We hypothesize that switches weaken this
contribution more for dense than lexical retrieval.

\subsection{Inspecting Retained Context}

We choose TopiOCQA development conversation 203, turn 8
\cite{adlakha2022topiocqadataset} to illustrate recovery of an older
referent across a later topic mention. ROCC retains 13 words from two
answers in a 30-token input.

\noindent\textbf{Current query}\enspace ``describe some of their characteristics''

\noindent\textbf{ROCC selection}\\
$a_4$\enspace ``International Committee of the Red Cross''\\
$a_5$\enspace ``a humanitarian organization based in Geneva, Switzerland''

\noindent\textbf{Rewrite excerpts}\\
$I_{64}$\enspace ``\ldots\ characteristics of the Auschwitz organization, \ldots''\\
$R_{64}$\enspace ``\ldots\ characteristics of the International Committee of the Red Cross (ICRC), \ldots''

$I_{64}$ truncates $a_4$ and $a_5$, retains the later Auschwitz mention,
and misses the gold passage in the top 1,000 BM25 results.
$R_{64}$ retrieves it at rank 1, versus rank 2 for the
209-token $I_{512}$ input.

\noindent\begin{minipage}{\columnwidth}
For a contrasting selection failure, conversation 199, turn 5
produces a 49-token selected input.

\noindent\textbf{Current query}\enspace ``where is the first place located on the island''

\noindent\textbf{ROCC selection}\\
$q_1$\enspace ``coney island in relation to manhattan''\\
$a_1$\enspace ``The southwestern section of the New York City borough of Brooklyn.''\\
$q_4$\enspace ``sights to see''\\
$a_4$\enspace ``Coney Island''

\noindent\textbf{Rewrite excerpts}\\
$I_{64}$\enspace ``Where is the New York Aquarium located \ldots''\\
$R_{64}$\enspace ``Where is Coney Island located, \ldots''

The original $a_4$ names the New York Aquarium. $I_{64}$ retains
this recent referent, whereas ROCC omits it. Gold-passage ranks
drop from 2 to 58 with BM25 and from 3 to 252 with ANCE.

\end{minipage}

These cases and the TopiOCQA depth-stratified gains
(Table~\ref{tab:strata}) motivate our hypothesis that selection especially
helps recover antecedents beyond the recency window. Preserving recent
referents remains essential.

\section{Limitations}
We evaluate two datasets with one frozen rewriter and offline relevance
judgments. The 512-WordPiece selector window limits history access,
and selection errors can propagate through rewriting into retrieval.
We excluded queries with only one prior turn from selector training.
In this group, estimated MRR was lower for $R_{64}$ than for $I_{64}$
in all four settings (Table~\ref{tab:strata}). Whether including such
queries in training would help remains untested.
The TopiOCQA BM25 cosine control warrants extension across backends
and datasets. We did not measure $G+2S$ processing time.
Future work includes general-purpose compressors,
QReCC error analysis, budget sweeps, a second rewriter, batch-one
end-to-end latency including retrieval, and user studies.

\section{Discussion and Conclusion}
Our results motivate optimizing conversational retrieval through
context selection, reformulation, and ranking. ROCC recovers quality
under tight budgets. The length-matched control supports the value
of learned content selection. The preferred use of selected
context varies across datasets. Fusion increases recall across all
four settings, making candidate coverage its most consistent benefit.

We hypothesize that selected wording preserves discriminative lexical
cues, while rewriting resolves references and expresses semantic
relations. Their relative value depends on the dataset and retriever,
explaining the different strongest route combinations. This motivates
selecting query-relevant context, producing a standalone semantic rewrite,
and retaining selected terms through query expansion or parallel retrieval.
Reranking the combined candidates is the next step toward converting
broader recall into stronger early precision.

On TopiOCQA, selection and rewriting at 64 tokens reduced mean
model-processing time per query by 34.8\% relative to 512-token
IterCQR in batches of up to 16. This measurement excludes retrieval
and fusion. We did not measure end-to-end latency for individual queries.
Future user studies could test whether showing retained spans helps
users inspect and correct the context after a topic switch.

\clearpage
\begingroup
\raggedright
\renewcommand{\bibfont}{\normalsize\interlinepenalty=10000}
\setlength{\bibsep}{4pt plus 1pt minus 2pt}
\bibliographystyle{ACM-Reference-Format}
\bibliography{references}
\clearpage
\endgroup
\appendix
\section{Reproducibility}
\label{app:repro}

\subsection{Code, checkpoints and software}
The \href{https://github.com/lazur2006/ROCC/tree/a733bc9ef8f94a86a064e29c56f85a39db6cab8e}{ROCC repository at commit \texttt{a733bc9ef8f9}}
provides the trained selector in \texttt{models/rocc} via Git LFS.
Its manifest records the SHA-256 checksums of the checkpoint
and training labels. The README links to the original teacher
annotations. Notebook 04 defines the annotation protocol, 05 trains
the selector, and 07a and 07b evaluate TopiOCQA and QReCC.
We use the base checkpoint from epoch three throughout.

We initialize MiniLM from revision \texttt{a50ef00143b4}
\cite{minilmcheckpoint}. Both datasets use the same frozen
TopiOCQA IterCQR T5-base weights (SHA-256 prefix
\texttt{1a25ceaf597bf92f}). For dense retrieval we use
\nolinkurl{castorini/ance-msmarco-passage} with limits of 64 query
and 384 passage tokens. We score 768-dimensional vectors by
exact inner product in float32.

Selector training used PyTorch \texttt{2.11.0+cu130}, Transformers
4.57.3 and \texttt{pytorch-crf} 0.7.2. Timing runs used Python
3.12.3, the same PyTorch build, dynamic padding and TF32 disabled.
Notebook 07a records Python 3.12.13, PyTorch \texttt{2.11.0+cu128}
and Transformers 5.13.1 for TopiOCQA ANCE. The release pins
Pyserini 2.0.0 and \texttt{faiss-cpu} 1.13.2. We computed the
intervals with Python 3.13.5, NumPy 2.3.4, pandas 2.3.3 and
SciPy 1.17.1.

\subsection{Span alignment and training}
\label{app:format}
The teacher reads turns in chronological order. Each turn has
three lines, \texttt{T\{turn\_id\}}, \texttt{Q: \{question\}} and
\texttt{A: \{answer\}}, with one blank line between turns.

We locate each span by its first exact match in the specified field.
If it is missing, we search all history fields for a unique matching
field, first exactly and then ignoring case. We restore the spelling
from the source and reject unresolved matches. Of 129,048 proposed
training spans, we accepted 128,510, including 1,277 repairs.

The selector reads turns from newest to oldest, question before
answer. We truncate only the history in the query--history pair.
We sort accepted character intervals by start and end. Each visible
history WordPiece takes the first interval with positive overlap.
A new interval gives B-KEEP. Consecutive pieces assigned to the
same interval receive I-KEEP. Unmatched pieces, including history
prefixes, receive O. We exclude the query, special tokens and
padding from the loss and decoding. The CRF learns transitions
without hard BIO constraints.

\par\addvspace{\medskipamount}
\noindent\begin{minipage}{\columnwidth}
\captionsetup{hypcap=false}
\captionof{table}{Class weights for the 7,791,957 supervised training
WordPieces. We use $w_c=N/(3n_c)$ with total count $N$.}
\label{tab:repro-weights}
\centering
\begin{tabular*}{\linewidth}{@{\extracolsep{\fill}}lrr@{}}
\toprule
Label & Count $n_c$ & Weight $w_c$ \\
\midrule
O      & 7,127,633 & 0.364401 \\
B-KEEP &   123,805 & 20.979112 \\
I-KEEP &   540,519 & 4.805232 \\
\bottomrule
\end{tabular*}
\end{minipage}\par\addvspace{\medskipamount}

We divide the weighted sum of token losses by the sum of the
target weights in the batch (Table~\ref{tab:repro-weights}).
For the CRF, we divide each negative log-likelihood by its visible
history length and average over sequences. Both loss coefficients
are 1. We clip the gradient norm at 1.0.

\newpage
\subsection{Random seeds and resampling}
We used seed 13 for student training and each timing run.
For $G+2S$, each query and sampled rewrite has a separate PyTorch
generator. Sample IDs follow \texttt{split:conversation:turn}
(e.g., \texttt{dev:203:8}). We join the string \texttt{13}, the sample ID
and the candidate name (\texttt{itercqr\_sample\_1} or
\texttt{itercqr\_sample\_2}) with NUL separators. We hash the UTF-8
bytes with SHA-256 and read the first eight bytes of the digest as
an unsigned big-endian integer. Both budgets use the same seed
for each query and candidate.

We initialize NumPy \texttt{default\_rng} with the seeds in
Table~\ref{tab:repro-seeds}, derived from the base seed 20261019.
For each subset of $m$ conversations, we sort their IDs
lexicographically and sample $m$ conversations uniformly with
replacement using multinomial counts. Routes and backends share
10,000 replicates in batches of 500. We recompute recovery per
replicate and use linearly interpolated percentiles.

\par\addvspace{\medskipamount}
\noindent\begin{minipage}{\columnwidth}
\captionsetup{hypcap=false}
\captionof{table}{Conversation bootstrap seeds for the reported
retrieval comparisons. Depth counts prior turns. Both topic
subsets exclude first turns.}
\label{tab:repro-seeds}
\centering\small\renewcommand{\arraystretch}{1.1}
\setlength{\tabcolsep}{1pt}
\begin{tabular*}{\linewidth}{@{\extracolsep{\fill}}lrr@{}}
\toprule
Subset & TopiOCQA & QReCC \\
\midrule
All & 11716704677809882912 & 3497564677093636501 \\
With history & 12903396152658751495 & 8305429560399626697 \\
Depth 1 & 16680850197251316245 & 2816575349153781437 \\
Depth 2--4 & 11211485356183850736 & 11238902379286136502 \\
Depth $\geq5$ & 16086498177419737036 & 18080266385797286642 \\
No switch & 13750710019041990328 & --- \\
Switch & 7004425705465464987 & --- \\
\bottomrule
\end{tabular*}
\end{minipage}\par\addvspace{\medskipamount}

\subsection{Teacher request and response schema}
We called Azure OpenAI v1 Chat Completions with
\texttt{gpt-5.4}, temperature 0, requested seed 42 and a limit of
1,400 completion tokens. The logs do not specify a dated model
snapshot. New requests may yield different labels. We passed the following
JSON schema separately as \texttt{rocc\_history\_labels} with
\texttt{strict} set to \texttt{true}.

\fvset{fontsize=\fontsize{7.5}{8.25}\selectfont,
  breaklines=true,breakautoindent=false,breakindent=0pt,
  breaksymbolleft={},listparameters={\setlength{\topsep}{3pt}}}
\begin{Verbatim}
{
  "type": "object", "additionalProperties": false,
  "required": ["sample_id", "spans"],
  "properties": {
    "sample_id": {"type": "string"},
    "spans": {"type": "array", "items": {
      "type": "object", "additionalProperties": false,
      "required": ["turn_id", "field", "label",
                   "text", "reason"],
      "properties": {
        "turn_id": {"type": "integer"},
        "field": {"type": "string",
                  "enum": ["question", "answer"]},
        "label": {"type": "string",
                  "enum": ["CONCEPT", "DEFINITION", "ENTITY",
                           "KEY_TERM", "RELATION_CUE"]},
        "text": {"type": "string"},
        "reason": {"type": "string"}
      }
    }}
  }
}
\end{Verbatim}

\onecolumn
\subsection{Teacher messages}
The user template takes the sample ID, current query, eligible turn IDs as a JSON list and the history formatted as described in Section~\ref{app:format}.

\noindent\textbf{System message}\par
\begin{Verbatim}
You create strict extractive labels for conversational retrieval. Return only valid JSON matching the requested schema.
\end{Verbatim}
\noindent\textbf{User message}\par
\begin{Verbatim}
You label extractive history-compression spans for a conversational retrieval rewrite model.

Use ONLY the current query and visible history below. Do not use outside knowledge, gold answers, passage text, or retrieval results.

Goal:
Select the set of exact substrings from the HISTORY that should be kept under a small token budget so a downstream T5 query rewriter can resolve the current query for sparse retrieval. Completeness of retrieval-relevant content matters more than minimality.

Allowed labels:
- ENTITY: named entities, canonical names, titles, dates, organizations, people, places, works, species/taxa, group names.
- CONCEPT: abstract concepts, theories, ideas, processes, events, or named-like topics that are not proper named entities, e.g. "social contract", "catabolism", "human metabolism".
- KEY_TERM: short non-entity lexical anchors or domain terms that are useful for sparse retrieval, e.g. "hormones", "cast", "music labels". Use only when ENTITY or CONCEPT alone is insufficient.
- DEFINITION: short definitional/descriptive answer spans that are not named entities but are essential to disambiguate the current query.
- RELATION_CUE: very short exact relation/predicate cues that connect selected spans to the current query, e.g. "created", "founded", "released", "plays", "singer", "given". Use sparingly.

Rules:
- First silently resolve what the current query refers to. Pronouns and elliptical follow-ups almost always refer to the topic of the most recent turns, not to earlier topics; after a topic switch, prefer the newest coherent topic. All selected spans must be about this resolved referent.
- Every span text must be copied exactly from one history question or answer.
- Use only these turn_id values: {allowed_turn_ids}.
- The returned sample_id must be exactly "{sample_id}".
- Do not paraphrase.
- Do not create fluent compressed sentences.
- Do not select spans from current_query. Select only from HISTORY.
- Empty spans are allowed only if no exact history span can plausibly identify the referent, topic, or domain of the current query.
- For elliptical or pronominal current queries using words like "it", "this", "these", "he", "she", "they", "the film", "the song", or short follow-ups like "how", select at least one best antecedent/topic span from recent HISTORY.
- For one-word follow-ups such as "how", "why", "when", "where", "who", or "what", first resolve against the immediately previous history turn. Keep the previous question's predicate/topic cue when needed, e.g. "die", "stored", "born", plus the canonical antecedent from earlier history.
- When the current query asks about an attribute or event (born, died, founded, released, married, location, date), also select the exact answer substring where that attribute is stated, including full canonical names, alternate names, places, and dates. The rewriter can only use words you select; too little context forces it to invent unrelated words that hurt retrieval.
- Prefer ENTITY or CONCEPT spans. Add KEY_TERM spans for non-entity domain words that help retrieval. Add DEFINITION spans for short answer content that identifies or disambiguates the topic. Add RELATION_CUE spans when the relation connects selected spans to the current query.
- Prefer completeness over minimality: include every span that materially improves sparse retrieval - the canonical topic entity, supporting entities, aliases and disambiguators, definitional answer content, and short relation cues.
- Aim for roughly 20 to 40 kept words in total across all spans when the history contains that much relevant content. Never pad with irrelevant or repeated text; with little relevant history, fewer words are correct.
- Do not return only a single entity when the current query asks for concept, origin, purpose, reason, meaning, objective, or "what is/what was" information and the history contains a short definitional answer span. In that case, include the referent ENTITY plus the shortest useful DEFINITION span.
- Mandatory DEFINITION check: if current_query contains "concept", "origin", "purpose", "meaning", "objective", or "why", and any previous history question asks "why is/was", "what is/was", "what are/were", or asks what something is given for/about, select one exact answer substring as DEFINITION unless the answer is empty or UNANSWERABLE.
- If the current query asks "by whom/created by/founded by/composed by/played by", include the target entity and, when visible, the relation cue or definition that makes that target entity unambiguous.
- Before returning, check whether a downstream query rewriter could form a specific retrieval query from your spans alone. If not, add one short DEFINITION or RELATION_CUE span from the history.
- Return JSON only. Do not copy an empty spans template when a useful antecedent/topic exists.

Sample:
sample_id: {sample_id}
current_query: {current_query}

HISTORY:
{history_block}

Return a JSON object matching the schema with sample_id "{sample_id}" and your selected spans.
\end{Verbatim}

\end{document}